\documentclass[journal]{IEEEtran}
\usepackage{amsmath,amssymb,amsfonts}
\usepackage{algorithmic}
\usepackage{algorithm}
\usepackage{array}
\usepackage{booktabs}
\usepackage{graphicx}
\usepackage{multirow}
\usepackage{textcomp}
\usepackage{xcolor}
\usepackage{microtype}
\usepackage[caption=false,font=footnotesize]{subfig}
\graphicspath{{./}{figures/}}

\begin{document}

\title{Class-Aware Fuzzy Prototype-Based EEG Workload Classification with Cross-Subject and Cross-Session Generalization}

\author{Ma Lei\textsuperscript{1},
        Shi Zhengyang\textsuperscript{1},
        and~Li Ting\textsuperscript{2}
\thanks{\textsuperscript{1}School of Information Science and Technology, Nantong University, Nantong 226019, China (e-mail: malei@ntu.edu.cn; szyily@stmail.ntu.edu.cn).}
\thanks{\textsuperscript{2}Institute of Biomedical Engineering, Chinese Academy of Medical Sciences \& Peking Union Medical College, Tianjin, China (e-mail: liting@ibme.cams.cn).}}
\maketitle

\begin{abstract}
EEG-based mental workload recognition is increasingly expected to operate outside controlled laboratory settings, where reliability is limited by signal stochasticity, physiological variability across subjects and sessions, and semantic ambiguity between neighboring cognitive states. Under this triple uncertainty, samples sharing the same workload label may occupy multiple latent neural sub-modes, whereas most existing deep EEG methods mainly pursue stronger feature extraction or global domain alignment. To address this structural gap, we propose a class-aware fuzzy multi-prototype framework for deployment-oriented workload decoding. Each workload class is represented by multiple learnable prototypes, and each sample is integrated through distance-based fuzzy memberships, reformulating classification as class-conditioned fuzzy evidence aggregation rather than direct single-head discrimination. This uncertainty-aware evidence mechanism is designed to preserve class-relevant multimodality under subject/session shift while exposing prototype-membership evidence for model-intrinsic interpretability. Experiments across four representative workload paradigms under within-subject, cross-subject, and cross-session settings show consistent advantages over benchmark-aligned baselines, especially in the more challenging target-free cross-subject and cross-session evaluations. Prototype-support and topographic analyses further provide preliminary evidence for reliability-aware interpretation and neurophysiological compatibility.
\end{abstract}


\section{Introduction}
EEG-based mental workload (MWL) assessment is increasingly important for adaptive human--machine interaction, neuroergonomics, safety monitoring, and wearable/IoT systems because it provides a direct neurophysiological interface to changing cognitive demand. As brain--computer interfaces move from controlled experiments toward realistic deployment, however, decoding reliability is dominated by three coupled uncertainty sources: stochastic signal fluctuations, physiological variability across users and sessions, and semantic ambiguity between gradual cognitive states. In these applications, the practical bottleneck is therefore no longer whether a model can fit one dataset or one user, but whether it can manage this uncertainty when workload inference is deployed across users and recording periods.

Recent EEG generalization studies have framed cross-subject and cross-session decoding as a dataset-shift problem caused by EEG non-stationarity \cite{apicella2024eeggenschift}. In EEG-based MWL, task type and elicitation design further affect the performance and comparability of learning models \cite{pusica2025mwlreview}, while cross-task MWL studies show that task-induced shifts can require explicit transfer or adaptation mechanisms \cite{wang2024scda_mwl}. Benchmark-oriented models such as EEGMeNet have advanced end-to-end workload decoding across multiple datasets and evaluation protocols \cite{kongwudhikunakorn2025eegmenet}. Nevertheless, the final decision geometry is still often governed by a crisp supervised classifier, which can be fragile when the target domain is unavailable during training and the same workload label appears through multiple neural expressions.

Existing deep EEG approaches have made substantial progress along three directions: stronger feature learning through CNNs, Transformers, and local/global temporal modeling; metric learning or domain adaptation for enhanced transferability; and calibration or transfer mechanisms tailored to specific operating conditions \cite{lawhern2018eegnet,ganin2016domain,wang2024scda_mwl,kongwudhikunakorn2025eegmenet}. These lines of work are valuable, yet they predominantly cast the problem as representation invariance or global domain alignment. What remains less explicit is the semantic side of uncertainty: under subject/session shift and task-heterogeneous evaluation, the same workload class may itself become structurally multimodal. If one label decomposes into several latent but class-relevant modes, stronger backbones and global alignment alone need not yield an adequate class model.

This observation motivates the central view of the present study. A workload class under realistic deployment is better modeled not as a single compact cluster, but as a collection of latent neural sub-modes shaped by subject-specific neurophysiology, session-dependent acquisition conditions, and task-evoked cognitive strategies. Under such shifts, the workload label is more appropriately represented as a fuzzy class-conditional evidence distribution than as a crisp centroid. From this perspective, the target of generalization is not only an invariant embedding $\mathbf{Z}$, but also a class model that preserves multiple label-relevant modes in $P(\mathbf{Z}\mid Y,e)$. Robust MWL decoding should therefore match shifted samples to class-relevant modes through soft association, rather than forcing them toward one centroid or one brittle hard boundary.

To address this structural gap, we propose a class-aware fuzzy multi-prototype evidence framework in which the encoder $g_{\theta}$ stabilizes the embedding, while the fuzzy layer $h_{\phi}$ performs the primary class modeling. For each class $k$, the model maintains $R$ learnable prototypes $\mathbf{C}_{k,r}$; given an embedding $\mathbf{z}$, it computes memberships $\mu_{k,r}(\mathbf{z})=\exp(-\beta\|\mathbf{z}-\mathbf{C}_{k,r}\|^2)/\sum_j \exp(-\beta\|\mathbf{z}-\mathbf{C}_{k,j}\|^2)$ and then forms a class-conditioned representative $\mathbf{p}_k(\mathbf{z})=\sum_r \mu_{k,r}(\mathbf{z})\mathbf{C}_{k,r}$. By aggregating $[\mathbf{z};\mathbf{p}_1(\mathbf{z});\ldots;\mathbf{p}_K(\mathbf{z})]$, the model reformulates conventional end-to-end classification as class-conditioned fuzzy evidence aggregation. In contrast to a single supervised classifier, this design explicitly models intra-class multimodality and exposes a prototype-membership interface for interpretation.

The main contributions of this paper are as follows:
\begin{enumerate}
\item We formulate deployment-oriented EEG workload recognition under an uncertainty-aware perspective that links signal stochasticity, physiological variability, and semantic ambiguity to class-conditional fuzzy evidence aggregation.
\item We propose a class-aware fuzzy multi-prototype layer that explicitly models multiple latent sub-modes within each workload class through distance-based fuzzy memberships and class-conditioned prototype evidence.
\item We provide model-intrinsic interpretability through prototype-membership evidence, including prototype-support-margin-based reliability analysis and preliminary workload-related neurophysiological compatibility analysis.
\item We validate the framework across four representative workload paradigms and multiple target-free generalization protocols. The convolutional--transformer backbone and optional DANN branch are supporting components, whereas the primary novelty lies in the class-aware fuzzy evidence geometry.
\end{enumerate}

The remainder of this paper is organized as follows: Section II formulates the problem and summarizes the main challenges of EEG-based mental workload classification. Section III presents the proposed framework in detail. Section IV describes the experimental setup and reports the results. Section V discusses the findings, limitations, and practical implications. Finally, Section VI concludes the paper. This progression moves from the deployment problem and its unresolved structural gap to the proposed class-aware fuzzy solution and the evidence supporting it.

\section{Problem Definition and Uncertainty Sources in EEG-Based Mental Workload Classification}
Let $\mathbf{x}_i^{(e)} \in \mathbb{R}^{C \times T}$ denote the $i$th EEG segment from domain index $e$, where $e$ primarily denotes a subject or a recording session in the present evaluation, and let $y_i \in \{0,1\}$ denote the workload label. The learning objective is to estimate a predictor $f:\mathbb{R}^{C \times T}\rightarrow\{0,1\}$ from source domains $\mathcal{D}_s$ such that it generalizes to a target domain set $\mathcal{D}_t$, where the evaluation domain satisfies $e^{\ast} \in \mathcal{D}_t$ and $\mathcal{D}_t \cap \mathcal{D}_s = \emptyset$, without using target-domain test samples during training or model selection. This formulation is more deployment-relevant than ordinary binary classification because the train and test distributions may differ in subject identity and temporal acquisition condition. Paradigm heterogeneity is examined by applying the same framework across four workload datasets, rather than by training on one workload paradigm and testing on another.

The deployment problem can be decomposed into three coupled uncertainty sources. First, signal stochasticity appears as low signal-to-noise ratio, artifacts, and non-stationary amplitude or phase fluctuations in EEG recordings \cite{schirrmeister2017deep}. Second, physiological variability changes the distribution of the same workload state across subjects and sessions \cite{li2021review,apicella2024eeggenschift}. Third, semantic ambiguity arises because workload is not a perfectly crisp state: transitions between low and high cognitive demand can be gradual, and samples near the decision boundary may reasonably share evidence with multiple latent cognitive modes. These uncertainty sources are not independent; stochastic signal variation can distort the feature manifold, physiological drift can move class-conditional modes, and semantic overlap can make a hard boundary unstable.

Formally, the central challenge is not only marginal covariate shift in $P(\mathbf{X})$, but also class-conditional structure shift in $P(\mathbf{Z}\mid Y,e)$ after embedding, where $\mathbf{Z}=g_{\theta}(\mathbf{X})$. EEG signals are high-dimensional, noisy, and non-stationary \cite{schirrmeister2017deep}, and inter-subject as well as intra-subject variability can alter how the same workload label is expressed in latent space \cite{li2021review,apicella2024eeggenschift}. As a result, samples with the same label need not form a single compact cluster. Instead, one class may decompose into multiple latent modes associated with different neurophysiological baselines, session states, or task-evoked strategies. Therefore, reducing only the marginal discrepancy $P(\mathbf{Z}\mid e)$ may be insufficient when the discriminative structure resides in multiple class-relevant modes \cite{apicella2024eeggenschift,wang2024scda_mwl,ma2024msda_interval,ma2024interval_da}. The problem requires a class model that can represent mode multiplicity while avoiding brittle hard assignment. This is precisely the structural difficulty that ordinary single-center classification tends to under-model.

Why is domain alignment alone insufficient? Domain alignment can reduce global discrepancy across domains and is therefore useful as auxiliary regularization, but if it collapses or ignores intra-class sub-modes, it may also suppress class-relevant evidence by over-smoothing meaningful heterogeneity \cite{wang2024scda_mwl,ma2024msda_interval,ma2024interval_da}. Fuzzy domain adaptation studies further suggest that uncertainty-aware representations can complement distribution alignment when observations or target structures are imprecise \cite{ma2024msda_interval,ma2024interval_da}. From this perspective, the goal is not merely to erase domain differences, but to re-encode uncertainty into computable evidence: the encoder should stabilize stochastic observations, while the class model should preserve workload-relevant multimodality and support transferable decisions. Motivated by this view, we treat DANN as a source-side auxiliary regularizer and use class-aware fuzzy prototypes as the primary mechanism for preserving label-relevant multimodality.

\section{Proposed Method}
The proposed architecture follows an uncertainty-centered division of labor. The encoder $g_{\theta}$ transforms noisy EEG segments into stabilized spatiotemporal embeddings, whereas the fuzzy prototype layer $h_{\phi}$ re-encodes the remaining semantic and physiological ambiguity into class-aware prototype evidence. From this perspective, the novelty does not lie in stacking more feature extractors, but in replacing a single-vector class representation with fuzzy multi-prototype class evidence that remains usable under subject/session shift while being applied consistently across workload paradigms.
\subsection{Model Architecture Overview}
The framework consists of a supporting backbone and a primary evidence-modeling layer. Following a task-driven fuzzy-BCI design logic, the backbone performs uncertainty re-encoding by extracting local physiological descriptors, long-range temporal context, temporal-scale robustness, and nuisance-suppressed channel features. The class-aware fuzzy layer then performs uncertainty resolution by converting the resulting embedding into class-conditioned prototype evidence used for both prediction and interpretation. The main components are:
\begin{enumerate}
\item EEGCNNStem: extracts physiologically plausible low-level temporal-spatial descriptors.
\item TransformerEncoder: stabilizes the embedding through long-range temporal dependency modeling.
\item MSTBlock: covers workload-related variability across multiple temporal scales.
\item SEBlock: suppresses nuisance channel variability before prototype matching.
\item ClassAwareFuzzyLayer: explicitly models class-conditioned multimodal structure through fuzzy prototype evidence.
\item Classification head: maps fuzzy-enhanced evidence to the workload decision.
\item DANN: optional auxiliary regularizer used only in selected harder protocols.
\end{enumerate}

\begin{figure*}[!t]
    \centering
    \includegraphics[width=0.98\textwidth]{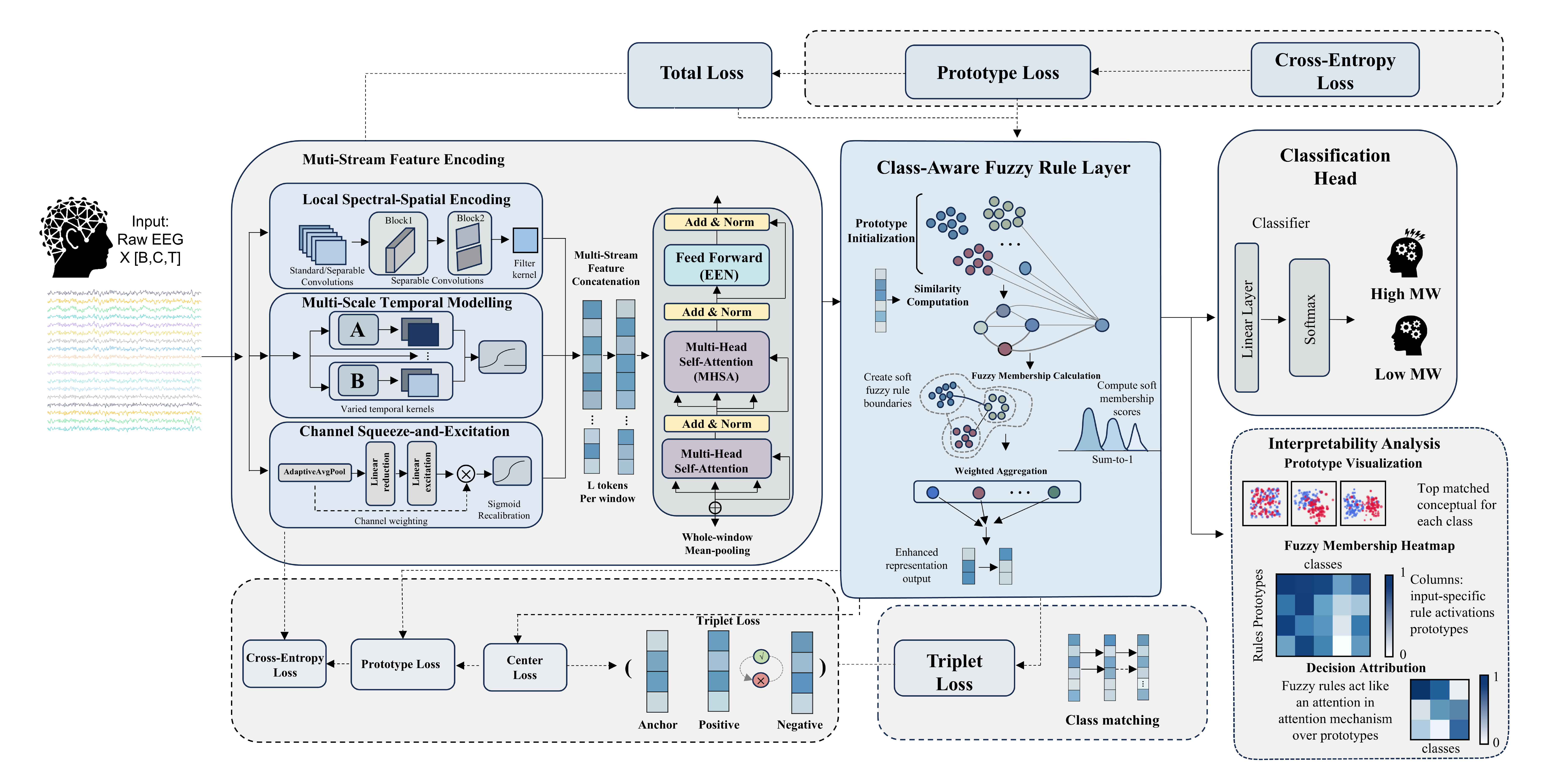}
    \caption{Overall architecture of the proposed framework for EEG-based mental workload classification. The backbone extracts stabilized spatiotemporal embeddings, and the class-aware fuzzy prototype layer converts them into class-conditioned prototype evidence for classification and interpretation. The diagram's prototype-related regularization refers to the DML regularization applied to fuzzy-enhanced features in Section~III-I, not to an additional standalone prototype loss.}
    \label{fig:architecture}
\end{figure*}
Fig.~\ref{fig:architecture} illustrates this separation. The backbone produces a stabilized embedding $\mathbf{F}_{se}$, but the decision geometry is defined only after the class-aware fuzzy layer constructs prototype memberships and class-conditioned representatives. This framing is important because it makes clear that the proposed method targets a structural bottleneck in class modeling rather than merely increasing backbone capacity.

\subsection{EEGCNNStem: Spatiotemporal Separated Convolution}
As the front end of the supporting backbone, the EEGCNNStem module adopts a spatiotemporal separated convolution design, processing temporal information first and spatial information second:

\begin{equation}
\mathbf{F}_t = \text{TemporalConv}(\mathbf{X}) \in \mathbb{R}^{D \times C \times T}
\end{equation}

\begin{equation}
\mathbf{F}_s = \text{SpatialConv}(\mathbf{F}_t) \in \mathbb{R}^{D \times 1 \times T}
\end{equation}

\begin{equation}
\mathbf{F}_{stem} = \text{PointwiseConv}(\mathbf{F}_s) \in \mathbb{R}^{D \times T}
\end{equation}

where TemporalConv uses 1$\times$K convolution kernels to extract temporal local patterns, SpatialConv uses C$\times$1 grouped convolutions for cross-channel spatial filtering, and PointwiseConv uses 1$\times$1 convolutions for feature fusion. This stage addresses the first requirement of the overall problem: providing physiologically plausible low-level descriptors so that later prototype evidence is grounded in meaningful local temporal-spatial structure rather than raw noisy observations.
\subsection{TransformerEncoder: Temporal Global Dependency Modeling}
Built on these low-level features, we employ a Transformer encoder to capture long-range temporal dependencies in EEG signals:

\begin{equation}
\mathbf{F}_{trans} = \text{TransformerEncoder}(\mathbf{F}_{stem}^T) \in \mathbb{R}^{T \times D}
\end{equation}

where TransformerEncoder consists of multiple layers of self-attention mechanisms and feed-forward networks, capable of modeling global temporal dependencies \cite{vaswani2017attention}. This module serves the deployment objective by stabilizing $\mathbf{z}$ against longer-range temporal variation, thereby making subsequent prototype matching less sensitive to local fluctuations that would otherwise distort class evidence.

\subsection{MSTBlock: Multi-Scale Temporal Feature Extraction}
To make the embedding more robust to workload dynamics expressed at different temporal scales, the backbone further applies a multi-scale temporal convolution block:

\begin{equation}
\mathbf{F}_{mst,i} = \text{Conv1D}_{k_i}(\mathbf{F}_{trans}^T) \in \mathbb{R}^{D_i \times T}
\end{equation}

\begin{equation}
\begin{aligned}
\mathbf{F}_{mst}
&= \text{Proj}\Bigl(
\text{Pool}\bigl(
\text{Concat}(\mathbf{F}_{mst,1}, \mathbf{F}_{mst,2}, \ldots, \mathbf{F}_{mst,m})
\bigr)
\Bigr) \\
&\in \mathbb{R}^{D}
\end{aligned}
\end{equation}

where $k_i$ represents convolution kernels of different sizes (e.g., 7, 15, 31) to capture short-term, medium-term, and long-term dependencies, respectively. This multi-scale coverage addresses temporal-scale variability in workload manifestation and therefore helps the backbone avoid collapsing distinct but class-relevant dynamics before the fuzzy layer models them explicitly.

\subsection{SEBlock: Channel Attention Mechanism}
Before prototype matching, we introduce a channel attention mechanism to adaptively reweight feature dimensions:

\begin{equation}
\mathbf{w} = \sigma(\mathbf{W}_2 \cdot \operatorname{ReLU}(\mathbf{W}_1 \cdot \mathbf{F}_{mst})) \in \mathbb{R}^{D}
\end{equation}

\begin{equation}
\mathbf{F}_{se} = \mathbf{F}_{mst} \odot \mathbf{w} \in \mathbb{R}^{D}
\end{equation}

where $\sigma$ denotes the sigmoid function, $\odot$ represents element-wise multiplication, and $\mathbf{W}_1$ and $\mathbf{W}_2$ are learnable weight matrices, following the squeeze-and-excitation design \cite{hu2018squeeze}. This yields the stabilized embedding $\mathbf{F}_{se}$ that is passed to the fuzzy class-modeling layer. The role of this stage is supportive but important: by reweighting feature channels before prototype matching, it reduces nuisance variability that would otherwise blur class-relevant multimodal structure.

\subsection{ClassAwareFuzzyLayer: Class-Aware Fuzzy Prototype Layer}
The class-aware fuzzy layer is the theoretical core of the framework. Let $\mathbf{z}=g_{\theta}(\mathbf{X})=\mathbf{F}_{se}\in\mathbb{R}^{D}$ denote the stabilized embedding. For $K$ classes and $R$ prototypes per class, we define a prototype tensor $\mathbf{C}\in\mathbb{R}^{K\times R\times D}$, where $\mathbf{C}_{k,r}$ is the $r$th prototype associated with class $k$. The parameter $\beta>0$ controls the sharpness of the distance-based assignment. The layer then computes class-conditioned fuzzy evidence in four steps:

\begin{equation}
d_{k,r}(\mathbf{z}) = \|\mathbf{z} - \mathbf{C}_{k,r}\|_2^2
\end{equation}

\begin{equation}
\mu_{k,r}(\mathbf{z})
=
\frac{\exp(-\beta d_{k,r}(\mathbf{z}))}
{\sum_{j=1}^{R}\exp(-\beta d_{k,j}(\mathbf{z}))}
=
\operatorname{softmax}_{r}\left(-\beta d_{k,r}(\mathbf{z})\right).
\label{eq:fuzzy_membership}
\end{equation}

\begin{equation}
\mathbf{p}_k(\mathbf{z}) = \sum_{r=1}^{R}\mu_{k,r}(\mathbf{z})\,\mathbf{C}_{k,r}
\end{equation}

\begin{equation}
\mathbf{F}_{\mathrm{fuzzy}} = \operatorname{ReLU}\!\left(\mathbf{W}_p[\mathbf{z};\mathbf{p}_1(\mathbf{z});\mathbf{p}_2(\mathbf{z});\ldots;\mathbf{p}_K(\mathbf{z})]\right)\in\mathbb{R}^{D}
\end{equation}

where $[\cdot;\cdot]$ denotes concatenation and $\mathbf{W}_p$ is a learnable projection. The quantity $\mu_{k,r}(\mathbf{z})$ measures prototype responsibility within class $k$, rather than a normalized probability across classes; for each fixed class $k$, $\sum_{r=1}^{R}\mu_{k,r}(\mathbf{z})=1$. This formulation approximates a class-conditional mixture structure: instead of assuming that one prototype is sufficient for one workload class, it allows each class to be represented by multiple latent sub-modes.

Fuzzy machine learning has been used to handle uncertainty, imprecise observations, and ambiguous relationships in data-driven learning \cite{lu2024fuzzyml}. This perspective is compatible with EEG workload decoding because ambiguous epochs should not be prematurely forced into a single crisp state when subject/session variation and gradual workload transitions remain present in the embedding. Soft prototype-based fuzzy inference further shows that prototypes can capture local data patterns and support interpretable reasoning through distances and prototype relations \cite{gu2024spafis}. The present layer adapts this principle to EEG workload decoding by allocating multiple prototypes inside each workload class, thereby turning the latent space into a class-conditioned evidence manifold rather than a single-centroid geometry.

For class-level interpretability, we further define the prototype support score
\begin{equation}
s_k(\mathbf{z})
=
\operatorname{LSE}_{r=1}^{R}\left(-\beta d_{k,r}(\mathbf{z})\right)
=
\log \sum_{r=1}^{R}\exp\left(-\beta d_{k,r}(\mathbf{z})\right).
\label{eq:prototype_support_score}
\end{equation}
and the cross-class normalized prototype support
\begin{equation}
q_k(\mathbf{z})
=
\frac{\exp(s_k(\mathbf{z}))}
{\sum_{c=1}^{K}\exp(s_c(\mathbf{z}))}
\label{eq:prototype_support}
\end{equation}
Here, $\mu_{k,r}$ explains which prototype within class $k$ provides the evidence, whereas $q_k$ summarizes how strongly the prototype set of class $k$ supports the sample relative to the competing classes.

Three properties are central. First, fuzzy memberships avoid brittle hard assignment under subject/session drift; a shifted sample can still retain partial support from several class-relevant prototypes, which makes soft association under shift preferable to one-shot assignment. Second, class-aware allocation prevents the prototypes from degenerating into class-agnostic clusters that happen to be close in the embedding space but are not aligned with workload labels. Third, the pair $(\mu_{k,r},q_k)$ yields interpretable evidence at two levels: $\mu_{k,r}$ quantifies latent sub-mode responsibility inside class $k$, while $q_k$ quantifies class-level prototype-support evidence across classes. These properties map directly to the uncertainty sources stated in Section~II: soft membership addresses semantic ambiguity, multi-prototype class modeling preserves physiological variability, and distance-based evidence aggregation reduces sensitivity to stochastic embedding perturbations. This interpretation is consistent with the original fuzzy-set motivation \cite{zadeh1965fuzzy}, with recent fuzzy machine learning perspectives on uncertainty-aware class modeling \cite{lu2024fuzzyml}, and with logic-oriented or visually interpretable fuzzy neural systems that retain human-readable evidence while preserving learning capacity \cite{alateeq2024logicfuzzy,juang2024visuallyfuzzy,zang2024linguisticfuzzy}.

This design is distinct from ordinary prototype classifiers and generic metric learning. Different from generic nearest-prototype or nearest-centroid classifiers, the proposed layer allocates multiple prototypes within each workload class and normalizes membership within each class, making the prototypes label-conditioned rather than class-agnostic. Different from metric learning alone, which mainly enforces separability, the proposed fuzzy layer exposes explicit prototype responsibilities and class-level support scores. Different from domain alignment, which mainly attempts to reduce discrepancy across domains, the fuzzy prototype layer preserves label-relevant multimodality and lets shifted samples retain partial support from several class-relevant prototypes. The layer therefore restructures the decision geometry around class-aware multi-prototype evidence while yielding a prototype-membership interface for interpretation.

The distinction from EEGMeNet is also important. EEGMeNet is a strong end-to-end workload baseline with local/global feature learning and supervised classification \cite{kongwudhikunakorn2025eegmenet}. The present framework retains the need for strong embedding extraction, but changes the decision geometry after embedding extraction: classification is mediated by class-aware fuzzy prototype evidence rather than by a single supervised classifier head. From this perspective, the main novelty lies in how workload evidence is structured, not merely in how features are extracted.

\subsection{Domain Adversarial Learning}
When a specific evaluation protocol calls for additional source-domain regularization, specifically in the N-Back and MAT-B cross-subject cross-session experiments, we optionally introduce an auxiliary domain-adversarial neural network (DANN) branch \cite{ganin2016domain}:

\begin{equation}
\mathbf{F}_{grl} = \text{GRL}_{\lambda}(\mathbf{F}_{\mathrm{fuzzy}})
\end{equation}

\begin{equation}
\mathbf{o} = \mathbf{W}_d \cdot \operatorname{ReLU}(\mathbf{W}_h \cdot \mathbf{F}_{grl})
\end{equation}

where GRL denotes the gradient reversal layer, $\lambda$ controls the adversarial strength, and $\mathbf{W}_h$ and $\mathbf{W}_d$ are the weights of the domain classifier. This branch is optional, is disabled in all other experimental settings, and is not intended as the main method. Its role is limited to source-side regularization in selected harder protocols, whereas preservation of class-relevant multimodality is handled by the fuzzy prototype layer.

\subsection{Classification Decision}
The final classification decision is based on the fuzzy-enhanced features:

\begin{equation}
\boldsymbol{\ell} = \mathbf{W}_{cls} \cdot \operatorname{Dropout}(\mathbf{F}_{\mathrm{fuzzy}})
\end{equation}

\begin{equation}
\hat{y} = \arg\max_k \ell_k .
\end{equation}
This decision stage matters because it makes the final prediction depend on fuzzy-enhanced, class-aware evidence rather than on the backbone embedding alone.

\subsection{Optimization Objective}
Consistent with the separation between the core fuzzy mechanism and supporting objectives, the overall training objective combines supervised classification with protocol-specific discriminability-enhancing regularization and optional domain-adversarial regularization on the training domains.

\begin{equation}
\mathcal{L}_{cls} = -\frac{1}{N}\sum_{i=1}^{N}\sum_{k=1}^{K} y_{i,k}\log(\operatorname{softmax}(\boldsymbol{\ell}_i)_k)
\end{equation}

Let $\mathbf{f}_i$ denote the fuzzy-enhanced feature of the $i$th sample. To further improve discriminability, we employ deep metric learning (DML) regularization consisting of triplet loss and center loss:
\begin{equation}
\mathcal{L}_{tri} = \frac{1}{|\mathcal{T}|}\sum_{(a,p,n)\in\mathcal{T}}
\max\left(0,\|\mathbf{f}_a-\mathbf{f}_p\|_2^2-\|\mathbf{f}_a-\mathbf{f}_n\|_2^2+m\right)
\end{equation}
\begin{equation}
\mathcal{L}_{ctr} = \frac{1}{N}\sum_{i=1}^{N}\|\mathbf{f}_i-\mathbf{c}_{y_i}\|_2^2
\end{equation}
where $\mathcal{T}$ denotes the set of valid triplets, $m$ is the triplet margin, and $\mathbf{c}_{y_i}$ is the learnable center of class $y_i$.

For domain-adversarial learning, the domain classifier is optimized by
\begin{equation}
\mathcal{L}_{dom} = -\frac{1}{N}\sum_{i=1}^{N}\sum_{j=1}^{J} \delta_{i,j}\log(\operatorname{softmax}(\mathbf{o}_i)_j)
\end{equation}

The total loss is written as
\begin{equation}
\mathcal{L} = \mathcal{L}_{cls} + \lambda_{tri}\mathcal{L}_{tri} + \lambda_{ctr}\mathcal{L}_{ctr} + \lambda_{dom}\mathcal{L}_{dom}
\end{equation}
where $\delta_{i,j}$ is the one-hot source-domain label for sample $i$, and $\lambda_{tri}$, $\lambda_{ctr}$, and $\lambda_{dom}$ control the contributions of triplet loss, center loss, and domain-adversarial loss, respectively. In the present experiments, $\lambda_{dom}$ is activated only for N-Back and MAT-B cross-subject cross-session evaluation; when DML or DANN is not used in a particular protocol, the corresponding coefficient is set to zero. No standalone prototype loss is introduced beyond these terms. Accordingly, DML and DANN are treated as auxiliary objectives around the prototype-based classifier, not as independent methodological claims. With the method defined in these terms, the experiments evaluate whether explicit class-aware fuzzy modeling is consistent with improved robustness under the considered protocols.

\section{Experiments and Evaluation}
The experiments are designed to evaluate whether the proposed fuzzy class model is consistent with improved robustness under the uncertainty sources discussed above, not merely whether one architecture outperforms another. Specifically, the reported evaluations probe three hypotheses: \textbf{H1)} if class-conditional multimodality matters, the proposed framework should show its clearest advantage under harder cross-subject and cross-session protocols rather than only under easier matched-condition settings; \textbf{H2)} if class-level prototype support is meaningful, larger prototype-support margins should be associated with higher prediction reliability; and \textbf{H3)} if the learned fuzzy evidence is physiologically compatible, prototype- and support-related analyses should align, at least preliminarily, with workload-related EEG differences. Strict train-on-one-paradigm/test-on-another-paradigm transfer is not performed; accordingly, the experiments should be read as validation across multiple workload paradigms under task-heterogeneous evaluation rather than as a paradigm-to-paradigm transfer study.

\subsection{Datasets and Preprocessing}
We evaluate the proposed framework across four representative EEG-based workload paradigms in an evaluation setup aligned with recent benchmark studies, including EEGMeNet \cite{kongwudhikunakorn2025eegmenet}. The purpose is to examine whether the same fuzzy evidence mechanism remains effective across paradigm heterogeneity while facing within-subject, cross-subject, and cross-session shifts. All four paradigms are treated as binary classification tasks (Low MW vs High MW). Unless otherwise stated, High MW is regarded as the positive class when computing SEN, SPEC, and F1.

\begin{itemize}
    \item \textbf{COG-BCI (N-Back)}: a working-memory workload paradigm.
    \item \textbf{COG-BCI (MAT-B)}: the Multi-Attribute Task Battery paradigm with multitasking demands.
    \item \textbf{EEGMAT (DMAT)}: a distributed multi-attribute workload paradigm.
    \item \textbf{SIMKAP (STEW)}: a simultaneous task environment workload paradigm.
\end{itemize}

\noindent
For multi-session paradigms (COG-BCI N-Back and COG-BCI MAT-B), we additionally evaluate cross-session generalization with a one-week interval between sessions, consistent with the multi-session comparison setting considered in EEGMeNet \cite{kongwudhikunakorn2025eegmenet}, which better reflects practical deployment scenarios where EEG distributions drift over time.

\noindent
\textbf{Preprocessing.} We adopt dataset-specific preprocessing pipelines chosen to remain aligned with the underlying dataset conventions and with the comparison setting used in recent workload benchmarks \cite{kongwudhikunakorn2025eegmenet}.

\noindent
\textbf{(1) COG-BCI (N-Back).}
Raw EEG signals are first segmented into task-related epochs. The recordings are then downsampled from 500~Hz to 250~Hz and bandpass filtered within 4--12~Hz. To improve signal quality, an automatic bad-channel detection procedure is applied, followed by interpolation. Ocular and muscle artifacts are further removed using independent component analysis (ICA). Finally, 62 EEG channels are retained by excluding the Cz and ECG channels.

\noindent
\textbf{(2) COG-BCI (MAT-B).}
We apply the same preprocessing procedure as in the COG-BCI N-Back dataset. Specifically, EEG signals are epoched according to the experimental protocol, downsampled from 500~Hz to 250~Hz, and bandpass filtered within 4--12~Hz. Automatic bad-channel detection with interpolation is performed, and ICA is employed for artifact removal. We keep 62 EEG channels by excluding the Cz and ECG channels.

\noindent
\textbf{(3) EEGMAT (DMAT).}
Following the benchmark setting, the EEG signals are bandpass filtered (1--40~Hz) and downsampled to 128~Hz. Artifact channels are removed based on amplitude and variance criteria, and the remaining channels are re-referenced. We then segment the continuous EEG into fixed-length windows for model input.

\noindent
\textbf{(4) SIMKAP (STEW).}
We follow the official benchmark preprocessing pipeline. The EEG is bandpass filtered and standardized, and then segmented into fixed-length windows according to the benchmark protocol.
Together, these datasets and preprocessing pipelines provide a benchmark-consistent basis for evaluating whether the proposed fuzzy class model improves deployment-relevant generalization rather than exploiting protocol differences.

\subsection{Evaluation Protocol and Adaptation Setting}
All four paradigms are treated as binary classification tasks (Low MW vs High MW), and High MW is regarded as the positive class when computing SEN, SPEC, and F1. The evaluation is designed to test target-free generalization under subject/session shift rather than any transductive adaptation setting.

For single-session cross-subject evaluation, we adopt strict leave-one-subject-out cross-validation (LOSOCV). In each fold, all samples from the held-out subject are reserved exclusively for testing and are not accessed during training. For cross-session within-subject evaluation, earlier session(s) of the same subject are used for training/validation and the held-out later session is used only for testing. For cross-session cross-subject evaluation, earlier session(s) from source subjects are used for training, whereas the held-out session of the unseen target subject is used only for evaluation.

The held-out target subject or session remains test-only in every protocol. No target-domain unlabeled data are used for training, and no target-domain test performance is used for model selection. The domain-adversarial branch is optional and, in the present study, is enabled only for the N-Back and MAT-B cross-subject cross-session evaluations; all single-session settings, all within-subject cross-session settings, and the remaining cross-domain settings are trained without DANN. When DANN is enabled, the domain labels are constructed only from source-domain identities available in the training fold (e.g., source subjects and/or source sessions). Therefore, all reported cross-subject and cross-session results should be interpreted as target-free generalization rather than transductive unsupervised domain adaptation. This protocol is important because it isolates whether the proposed class-aware fuzzy modeling transfers without access to target-domain information.

\subsection{Implementation Details}
The same model family described in Section III is used across all paradigms, whereas the training recipe is protocol-specific. Protocol-dependent options such as the prototype number, auxiliary loss weights, and DANN usage are selected using only source-side validation data from the training portion of each fold. The held-out target subject or session is never used for training, validation, or model selection. No target-domain unlabeled data are used during model fitting or model selection. Reported mean $\pm$ SE values are computed over the evaluation folds defined by each protocol. DANN is enabled only for the N-Back and MAT-B cross-subject cross-session evaluations; all other settings are trained without DANN. When DANN is enabled, domain labels are constructed only from source-domain identities available in the training fold. All baselines reported in the main tables are evaluated in the same preprocessing and split pipeline. For methods with released implementations, the corresponding open-source code is run under the present data pipeline and protocol definitions; otherwise, the baseline is reproduced within the same evaluation framework.

\subsection{Literature-Guided Baseline Selection}
To make the comparison space explicit, baseline and protocol selection was guided by a targeted literature-contextualization procedure following the transparency logic of PRISMA-style screening \cite{page2021prisma}. We searched peer-reviewed studies on EEG workload decoding, fuzzy or neuro-fuzzy EEG modeling, and cross-subject/cross-session EEG generalization in major databases including Web of Science, IEEE Xplore, PubMed, and CNKI. Studies were retained when they used EEG as the primary signal, addressed workload classification or uncertainty-aware EEG decoding, and provided reproducible model families or benchmark-relevant protocols. Studies were excluded from baseline consideration when they were outside neural decoding, lacked sufficient experimental detail, or did not match the target-free evaluation setting considered here. This process was used to contextualize the experimental design and baseline families; it is not presented as a standalone bibliometric contribution. The resulting comparison covers classical spatial filtering, compact CNNs, recurrent and attention-based networks, recent convolutional-transformer models, and the benchmark-oriented EEGMeNet model.

\subsection{Single-Session Evaluation}
We first evaluate within-subject and cross-subject performance in the single-session setting. The key question here is not only whether the model can separate workload levels under matched recording conditions, but whether that separation remains valid when the test subject is unseen. Following the benchmark-aligned evaluation setup used in this study \cite{kongwudhikunakorn2025eegmenet}, within-subject results are obtained by training and testing on the same subject (with subject-wise splits), while cross-subject results are reported under strict leave-one-subject-out cross-validation (LOSOCV). We compare the proposed framework against classical and recent deep baselines. The compared methods include FBCSP-SVM \cite{ang2012fbcsp}, EEGNet \cite{lawhern2018eegnet}, EEGLearn \cite{bashivan2016eeglearn}, LSCCN \cite{yu2023lsccn}, BLSTM \cite{graves2005blstm}, MuLHiTA \cite{xia2023mulhita}, EEG Conformer \cite{song2023eegconformer}, EEG-Deformer \cite{ding2025eegdeformer}, CTNet \cite{zhao2024ctnet}, and EEGMeNet \cite{kongwudhikunakorn2025eegmenet}. All rows in Table~\ref{tab:single_session} are produced under the same preprocessing pipeline and the same protocol definitions, including the matched within-subject and LOSOCV settings where applicable. Accordingly, the single-session comparison should be interpreted as a locally reproduced benchmark under consistent splits.

\begin{table*}[!t]
\caption{Single-session classification results (mean $\pm$ SE, \%) under within-subject and cross-subject validation. Mean $\pm$ SE is computed over the subject-wise evaluation folds defined by each protocol. ACC: accuracy; SEN: sensitivity; SPEC: specificity; F1: F1-score. The best result in each column is in bold among the compared methods listed in the table.}
\label{tab:single_session}
\centering
\setlength{\tabcolsep}{3.1pt}
\renewcommand{\arraystretch}{1.12}
\scriptsize
\resizebox{\textwidth}{!}{%
\begin{tabular}{@{}llcccccccc@{}}
\toprule
Dataset & Method
& \multicolumn{4}{c}{Within-subject}
& \multicolumn{4}{c}{Cross-subject (LOSOCV)} \\
\cmidrule(lr){3-10}
& & ACC(\%) & SEN(\%) & SPEC(\%) & F1(\%) & ACC(\%) & SEN(\%) & SPEC(\%) & F1(\%) \\
\midrule

N-Back
& FBCSP-SVM~\cite{ang2012fbcsp} & 71.55$\pm$3.21 & 68.62$\pm$4.60 & 74.48$\pm$3.86 & 69.02$\pm$4.11 & 51.44$\pm$2.33 & 54.56$\pm$4.99 & 48.31$\pm$5.16 & 49.65$\pm$3.82 \\
& EEGNet~\cite{lawhern2018eegnet} & 72.76$\pm$3.31 & 70.69$\pm$4.06 & 74.83$\pm$4.54 & 71.62$\pm$3.47 & 63.49$\pm$1.68 & 61.24$\pm$3.91 & 65.73$\pm$3.52 & 61.11$\pm$2.47 \\
& EEGLearn~\cite{bashivan2016eeglearn} & 60.52$\pm$3.20 & 56.21$\pm$4.72 & 64.83$\pm$4.43 & 56.37$\pm$4.41 & 59.45$\pm$1.57 & 61.21$\pm$4.64 & 57.69$\pm$4.82 & 57.44$\pm$3.12 \\
& LSCCN~\cite{yu2023lsccn} & 48.10$\pm$2.14 & 45.86$\pm$3.76 & 50.34$\pm$3.95 & 45.60$\pm$2.64 & 50.04$\pm$0.74 & 49.71$\pm$0.79 & 50.36$\pm$1.11 & 49.86$\pm$0.69 \\
& BLSTM~\cite{graves2005blstm} & 55.34$\pm$3.29 & 50.00$\pm$5.81 & 60.69$\pm$4.65 & 48.24$\pm$5.07 & 52.12$\pm$0.93 & 52.26$\pm$3.56 & 51.98$\pm$3.64 & 50.59$\pm$1.98 \\
& MuLHiTA~\cite{xia2023mulhita} & 69.48$\pm$3.28 & 64.48$\pm$4.46 & 74.48$\pm$4.67 & 66.20$\pm$4.23 & 53.75$\pm$1.55 & 46.55$\pm$4.56 & 60.96$\pm$3.98 & 47.06$\pm$3.33 \\
& EEG Conformer~\cite{song2023eegconformer} & 72.41$\pm$3.64 & 75.17$\pm$4.78 & 69.66$\pm$5.58 & 71.69$\pm$4.27 & 53.07$\pm$2.29 & 65.27$\pm$5.93 & 40.88$\pm$5.73 & 54.43$\pm$3.73 \\
& EEG-Deformer~\cite{ding2025eegdeformer} & 73.97$\pm$3.68 & 76.90$\pm$4.71 & 71.03$\pm$5.77 & 73.61$\pm$4.24 & 56.88$\pm$2.36 & 63.65$\pm$6.19 & 50.11$\pm$6.35 & 54.49$\pm$4.52 \\
& CTNet~\cite{zhao2024ctnet} & 70.69$\pm$4.04 & 74.14$\pm$4.72 & 67.24$\pm$6.12 & 71.06$\pm$4.23 & 55.84$\pm$1.98 & 59.45$\pm$5.49 & 52.23$\pm$5.60 & 53.50$\pm$3.63 \\
& EEGMeNet~\cite{kongwudhikunakorn2025eegmenet} & 81.03$\pm$2.66 & 82.41$\pm$3.50 & 79.66$\pm$4.15 & 80.90$\pm$2.91 & 64.82$\pm$2.19 & 63.69$\pm$5.00 & 65.95$\pm$4.05 & 61.07$\pm$3.89 \\
& Ours & \textbf{83.10$\pm$2.71} & \textbf{84.14$\pm$3.36} & \textbf{82.07$\pm$3.32} & \textbf{82.97$\pm$2.82} & \textbf{79.66$\pm$1.72} & \textbf{79.22$\pm$3.72} & \textbf{80.10$\pm$3.67} & \textbf{78.22$\pm$2.86} \\
\midrule

MAT-B
& FBCSP-SVM~\cite{ang2012fbcsp} & 82.30$\pm$1.74 & 80.23$\pm$2.64 & 84.37$\pm$1.94 & 81.52$\pm$1.95 & 76.49$\pm$1.66 & 69.52$\pm$2.67 & 83.45$\pm$2.57 & 74.19$\pm$1.99 \\
& EEGNet~\cite{lawhern2018eegnet} & 91.15$\pm$1.99 & 90.34$\pm$2.35 & 91.95$\pm$2.30 & 90.96$\pm$1.99 & 75.89$\pm$2.37 & 75.01$\pm$4.75 & 76.76$\pm$5.02 & 73.89$\pm$2.96 \\
& EEGLearn~\cite{bashivan2016eeglearn} & 72.53$\pm$2.20 & 64.83$\pm$3.21 & 80.23$\pm$2.26 & 69.44$\pm$2.77 & 82.65$\pm$1.48 & 82.11$\pm$2.19 & 83.20$\pm$3.48 & 82.66$\pm$1.33 \\
& LSCCN~\cite{yu2023lsccn} & 50.92$\pm$1.64 & 52.18$\pm$2.41 & 49.66$\pm$2.65 & 51.10$\pm$1.83 & 50.09$\pm$0.52 & 50.57$\pm$0.72 & 49.62$\pm$0.71 & 50.29$\pm$0.57 \\
& BLSTM~\cite{graves2005blstm} & 60.46$\pm$2.18 & 61.61$\pm$3.15 & 59.31$\pm$2.72 & 60.29$\pm$2.47 & 81.51$\pm$1.46 & 84.91$\pm$1.83 & 78.10$\pm$3.11 & 82.29$\pm$1.26 \\
& MuLHiTA~\cite{xia2023mulhita} & 73.33$\pm$2.24 & 71.72$\pm$2.70 & 74.94$\pm$2.95 & 72.74$\pm$2.32 & 78.20$\pm$1.74 & 82.64$\pm$2.46 & 73.75$\pm$3.78 & 79.23$\pm$1.48 \\
& EEG Conformer~\cite{song2023eegconformer} & 91.38$\pm$1.12 & 90.34$\pm$1.71 & 92.41$\pm$1.58 & 91.20$\pm$1.14 & 73.86$\pm$2.20 & 70.33$\pm$4.45 & \textbf{83.89$\pm$4.47} & 72.40$\pm$3.95 \\
& EEG-Deformer~\cite{ding2025eegdeformer} & 85.52$\pm$1.89 & 82.53$\pm$3.59 & 88.51$\pm$2.41 & 83.98$\pm$2.57 & 78.38$\pm$1.86 & 77.92$\pm$3.61 & 78.85$\pm$4.49 & 77.63$\pm$2.03 \\
& CTNet~\cite{zhao2024ctnet} & 91.26$\pm$1.36 & 92.18$\pm$1.62 & 90.34$\pm$1.61 & 91.31$\pm$1.38 & 79.59$\pm$2.22 & 77.18$\pm$4.09 & 81.99$\pm$4.10 & 77.65$\pm$2.96 \\
& EEGMeNet~\cite{kongwudhikunakorn2025eegmenet} & 86.21$\pm$1.99 & 90.80$\pm$1.63 & 81.61$\pm$4.14 & 87.37$\pm$1.53 & 79.69$\pm$1.59 & 77.27$\pm$3.49 & 82.11$\pm$3.62 & 78.29$\pm$2.16 \\
& Ours & \textbf{93.04$\pm$0.90} & \textbf{92.78$\pm$0.97} & \textbf{93.29$\pm$0.91} & \textbf{92.99$\pm$0.91} & \textbf{83.50$\pm$2.19} & \textbf{87.60$\pm$2.41} & 79.40$\pm$4.69 & \textbf{84.57$\pm$1.77} \\
\midrule

DMAT
& FBCSP-SVM~\cite{ang2012fbcsp} & 88.45$\pm$1.82 & 87.80$\pm$2.55 & 89.11$\pm$2.08 & 88.12$\pm$1.93 & \textbf{70.60$\pm$2.34} & 69.31$\pm$5.15 & \textbf{71.89$\pm$5.13} & 67.64$\pm$3.71 \\
& EEGNet~\cite{lawhern2018eegnet} & 56.17$\pm$3.07 & 50.62$\pm$8.37 & 61.73$\pm$8.29 & 42.87$\pm$6.51 & 61.01$\pm$2.23 & 61.24$\pm$5.22 & 60.78$\pm$4.85 & 58.23$\pm$3.55 \\
& EEGLearn~\cite{bashivan2016eeglearn} & 64.51$\pm$3.87 & 77.16$\pm$5.35 & 51.85$\pm$6.91 & 66.88$\pm$4.45 & 53.74$\pm$1.42 & 49.07$\pm$5.34 & 58.40$\pm$5.33 & 47.24$\pm$3.76 \\
& LSCCN~\cite{yu2023lsccn} & 39.41$\pm$0.67 & 50.42$\pm$1.07 & 48.19$\pm$0.93 & 36.27$\pm$0.90 & 50.00$\pm$0.84 & 49.60$\pm$1.45 & 50.40$\pm$1.18 & 49.62$\pm$1.06 \\
& BLSTM~\cite{graves2005blstm} & 58.64$\pm$3.22 & 55.56$\pm$5.63 & 61.73$\pm$5.17 & 54.07$\pm$4.46 & 53.21$\pm$1.05 & 59.39$\pm$4.18 & 47.02$\pm$3.58 & 54.16$\pm$2.20 \\
& MuLHiTA~\cite{xia2023mulhita} & 71.81$\pm$2.53 & 72.31$\pm$3.18 & 73.36$\pm$2.72 & 69.26$\pm$3.08 & 61.02$\pm$1.88 & 65.27$\pm$4.44 & 56.77$\pm$5.05 & 59.36$\pm$3.05 \\
& EEG Conformer~\cite{song2023eegconformer} & 81.17$\pm$3.46 & 76.54$\pm$4.81 & 85.80$\pm$4.05 & 79.10$\pm$3.93 & 66.60$\pm$2.28 & 67.36$\pm$4.98 & 68.98$\pm$4.96 & 63.24$\pm$3.46 \\
& EEG-Deformer~\cite{ding2025eegdeformer} & 82.72$\pm$3.24 & 87.04$\pm$4.48 & 78.40$\pm$5.10 & 82.72$\pm$3.67 & 67.53$\pm$2.38 & 73.48$\pm$4.20 & 61.57$\pm$6.04 & 68.34$\pm$2.78 \\
& CTNet~\cite{zhao2024ctnet} & 76.23$\pm$5.18 & 70.99$\pm$6.45 & 81.48$\pm$5.36 & 72.27$\pm$6.44 & 59.59$\pm$2.55 & 66.07$\pm$4.70 & 53.11$\pm$5.02 & 60.46$\pm$3.20 \\
& EEGMeNet~\cite{kongwudhikunakorn2025eegmenet} & 90.74$\pm$2.37 & 92.59$\pm$2.86 & 88.89$\pm$3.98 & 90.88$\pm$2.41 & 63.72$\pm$3.02 & 66.87$\pm$6.05 & 60.58$\pm$6.41 & 61.36$\pm$4.37 \\
& Ours & \textbf{93.11$\pm$1.70} & \textbf{93.88$\pm$1.61} & \textbf{92.35$\pm$2.51} & \textbf{93.02$\pm$1.74} & 68.35$\pm$2.54 & \textbf{75.40$\pm$4.42} & 61.31$\pm$5.64 & \textbf{69.19$\pm$3.02} \\
\midrule

STEW
& FBCSP-SVM~\cite{ang2012fbcsp} & 88.54$\pm$2.06 & 82.64$\pm$3.84 & 94.44$\pm$1.81 & 85.23$\pm$3.09 & 73.54$\pm$2.54 & 80.42$\pm$3.65 & 66.67$\pm$5.06 & 74.29$\pm$2.86 \\
& EEGNet~\cite{lawhern2018eegnet} & 83.75$\pm$3.24 & 82.50$\pm$4.11 & 85.00$\pm$3.34 & 81.97$\pm$3.89 & 79.84$\pm$2.28 & 74.32$\pm$3.82 & \textbf{85.36$\pm$3.39} & 76.26$\pm$3.18 \\
& EEGLearn~\cite{bashivan2016eeglearn} & 70.83$\pm$3.29 & 71.25$\pm$4.37 & 70.42$\pm$4.87 & 68.93$\pm$3.87 & 78.41$\pm$1.92 & 78.89$\pm$3.32 & 77.93$\pm$3.60 & 77.20$\pm$2.40 \\
& LSCCN~\cite{yu2023lsccn} & 88.80$\pm$2.48 & 88.54$\pm$3.15 & 89.06$\pm$3.06 & 88.08$\pm$2.65 & 75.25$\pm$2.39 & 72.02$\pm$4.71 & 78.49$\pm$3.97 & 69.70$\pm$4.16 \\
& BLSTM~\cite{graves2005blstm} & 57.08$\pm$2.86 & 60.42$\pm$4.71 & 53.75$\pm$4.73 & 53.16$\pm$3.16 & 71.14$\pm$1.92 & 73.59$\pm$3.61 & 68.69$\pm$3.88 & 68.84$\pm$2.33 \\
& MuLHiTA~\cite{xia2023mulhita} & 59.17$\pm$2.54 & 55.00$\pm$4.78 & 63.33$\pm$4.47 & 52.42$\pm$4.03 & 58.95$\pm$0.93 & 57.26$\pm$1.88 & 60.64$\pm$2.03 & 57.69$\pm$1.18 \\
& EEG Conformer~\cite{song2023eegconformer} & 92.92$\pm$1.95 & 93.33$\pm$3.00 & 92.50$\pm$2.77 & 91.48$\pm$3.01 & 81.59$\pm$2.05 & 82.09$\pm$3.27 & 81.08$\pm$3.71 & 80.51$\pm$2.62 \\
& EEG-Deformer~\cite{ding2025eegdeformer} & 89.38$\pm$2.57 & 90.42$\pm$3.72 & 88.33$\pm$4.12 & 87.61$\pm$3.53 & 75.39$\pm$2.24 & 72.92$\pm$4.35 & 77.87$\pm$4.54 & 71.38$\pm$3.55 \\
& CTNet~\cite{zhao2024ctnet} & 81.25$\pm$3.17 & 82.08$\pm$3.68 & 80.42$\pm$4.59 & 79.38$\pm$3.59 & 79.90$\pm$2.20 & 80.52$\pm$3.36 & 79.28$\pm$4.49 & 77.28$\pm$2.86 \\
& EEGMeNet~\cite{kongwudhikunakorn2025eegmenet} & 89.79$\pm$2.26 & 90.00$\pm$2.92 & 89.58$\pm$2.79 & 89.12$\pm$2.74 & 72.66$\pm$2.27 & 75.96$\pm$4.01 & 69.37$\pm$4.58 & 71.40$\pm$2.96 \\
& Ours & \textbf{96.04$\pm$1.39} & \textbf{95.00$\pm$2.42} & \textbf{97.08$\pm$1.57} & \textbf{95.09$\pm$2.02} & \textbf{83.22$\pm$1.95} & \textbf{84.57$\pm$2.49} & 81.87$\pm$3.93 & \textbf{83.44$\pm$1.99} \\
\bottomrule
\end{tabular}%
}
\end{table*}

Across all four paradigms, the most informative pattern is the cross-subject result: the proposed framework achieves the highest reported cross-subject F1-score in every case, indicating that its clearest numerical advantage appears when subject-dependent distribution shift is introduced. In Table~\ref{tab:single_session}, the Ours row exceeds the EEGMeNet row in cross-subject F1 by \textbf{+17.15}, \textbf{+6.28}, \textbf{+7.83}, and \textbf{+12.04} percentage points on N-Back, MAT-B, DMAT, and STEW, respectively. This pattern matters for deployment because a model that performs well only within subject is still limited by user-specific calibration, whereas improved LOSOCV performance indicates more reliable transfer to unseen users. The gains are therefore more consistent with better modeling of class-conditional multimodality than with merely using a stronger backbone: the backbone supplies a stable embedding, but the class-aware fuzzy layer changes how class evidence is organized by allowing the same workload label to be represented through multiple prototypes rather than a single shared geometry across subjects. On MAT-B, the proposed framework attains the highest reported cross-subject ACC, SEN, and F1 among the reproduced baselines, whereas EEG Conformer yields the highest reported cross-subject SPEC, indicating that prototype-based aggregation is compatible with improved overall recognition balance on this challenging multitasking paradigm. On DMAT, the proposed framework attains the highest reported within-subject ACC, SEN, SPEC, and F1, while in the cross-subject setting FBCSP-SVM yields the highest ACC and SPEC and the proposed framework yields the highest SEN and F1. This pattern suggests that when class structure is modeled more explicitly, the resulting robustness can improve sensitivity and overall recognition quality even when some conventional metrics remain competitive for strong handcrafted baselines. This first set of results therefore motivates the next question: whether the same class-aware advantage persists under temporal drift as well as subject shift.

\subsection{Cross-Session Evaluation}
We further evaluate temporal generalization with a one-week session gap. This setting tests whether the learned class structure remains usable after session drift, and the cross-subject cross-session protocol is the closest approximation in this study to a deployment scenario with compounded distribution shift. Consistent with the benchmark-aligned multi-session setting used for the present comparison \cite{kongwudhikunakorn2025eegmenet}, we report both \emph{within-subject cross-session} (train on earlier session(s) of the same subject and test on the held-out session) and \emph{cross-subject cross-session} (train on earlier session(s) from source subjects and test on the held-out session of an unseen target subject). As in the single-session setting, the reported baselines are reproduced or run from released implementations within the same preprocessing and evaluation pipeline, including FBCSP-SVM \cite{ang2012fbcsp}, EEGNet \cite{lawhern2018eegnet}, EEGLearn \cite{bashivan2016eeglearn}, LSCCN \cite{yu2023lsccn}, BLSTM \cite{graves2005blstm}, MuLHiTA \cite{xia2023mulhita}, EEG Conformer \cite{song2023eegconformer}, EEG-Deformer \cite{ding2025eegdeformer}, CTNet \cite{zhao2024ctnet}, and EEGMeNet \cite{kongwudhikunakorn2025eegmenet}. Table~\ref{tab:cross_session} summarizes the resulting multi-session comparison under consistent splits. The proposed method is evaluated under the same within-subject cross-session and cross-subject cross-session protocol definitions.

\begin{table*}[!t]
\caption{Cross-session (one-week interval) classification results (mean $\pm$ SE, \%). Mean $\pm$ SE is computed over the subject-wise evaluation folds defined by each protocol. Within: within-subject cross-session; Cross: cross-subject cross-session. ACC: accuracy; SEN: sensitivity; SPEC: specificity; F1: F1-score. The best result in each column is in bold among the compared methods listed in the table.}
\label{tab:cross_session}
\centering
\setlength{\tabcolsep}{2.8pt}
\renewcommand{\arraystretch}{1.10}
\footnotesize
\resizebox{\textwidth}{!}{%
\begin{tabular}{@{}llcccccccc@{}}
\toprule
Dataset & Method
& \multicolumn{4}{c}{Within-subject}
& \multicolumn{4}{c}{Cross-subject} \\
\cmidrule(lr){3-10}
& & ACC(\%) & SEN(\%) & SPEC(\%) & F1(\%) & ACC(\%) & SEN(\%) & SPEC(\%) & F1(\%) \\
\midrule

N-Back
& FBCSP-SVM~\cite{ang2012fbcsp} & 57.70$\pm$1.93 & 49.28$\pm$6.09 & \textbf{66.13$\pm$5.09} & 47.51$\pm$4.72 & 55.50$\pm$1.11 & 64.69$\pm$4.94 & 46.30$\pm$4.98 & 55.96$\pm$3.11 \\
& EEGNet~\cite{lawhern2018eegnet} & 58.30$\pm$1.96 & 65.09$\pm$6.04 & 51.51$\pm$6.26 & 55.94$\pm$4.19 & 63.11$\pm$1.83 & 62.93$\pm$5.29 & 63.29$\pm$5.21 & 59.10$\pm$4.00 \\
& EEGLearn~\cite{bashivan2016eeglearn} & 53.36$\pm$2.75 & 50.57$\pm$5.66 & 56.14$\pm$6.06 & 47.02$\pm$4.70 & 61.01$\pm$1.51 & 62.72$\pm$5.06 & 59.30$\pm$5.41 & 58.01$\pm$3.61 \\
& LSCCN~\cite{yu2023lsccn} & 48.96$\pm$0.71 & 51.01$\pm$1.20 & 46.91$\pm$1.06 & 49.85$\pm$0.88 & 50.83$\pm$0.60 & 50.90$\pm$0.84 & 50.75$\pm$0.89 & 50.82$\pm$0.65 \\
& BLSTM~\cite{graves2005blstm} & 49.32$\pm$1.39 & 52.26$\pm$4.66 & 46.37$\pm$5.08 & 47.40$\pm$3.21 & 54.13$\pm$1.00 & 40.45$\pm$3.91 & \textbf{67.82$\pm$3.67} & 43.83$\pm$3.02 \\
& MuLHiTA~\cite{xia2023mulhita} & 54.02$\pm$2.10 & 57.36$\pm$4.89 & 50.68$\pm$5.42 & 52.34$\pm$3.59 & 59.32$\pm$1.87 & 57.26$\pm$4.87 & 61.39$\pm$5.20 & 54.57$\pm$4.01 \\
& EEG Conformer~\cite{song2023eegconformer} & 61.14$\pm$2.36 & 66.95$\pm$5.69 & 55.32$\pm$6.64 & 59.70$\pm$3.95 & 56.99$\pm$2.08 & 70.47$\pm$4.96 & 43.50$\pm$6.37 & 60.18$\pm$2.63 \\
& EEG-Deformer~\cite{ding2025eegdeformer} & 59.25$\pm$1.95 & \textbf{75.65$\pm$5.49} & 42.85$\pm$6.35 & 61.39$\pm$3.73 & 61.67$\pm$1.60 & 65.84$\pm$5.15 & 57.51$\pm$5.49 & 59.90$\pm$3.30 \\
& CTNet~\cite{zhao2024ctnet} & 61.48$\pm$2.56 & 63.11$\pm$6.42 & 59.84$\pm$6.18 & 56.41$\pm$5.04 & 62.46$\pm$1.97 & 68.43$\pm$5.55 & 56.50$\pm$6.04 & 60.76$\pm$3.91 \\
& EEGMeNet~\cite{kongwudhikunakorn2025eegmenet} & 58.30$\pm$1.96 & 65.09$\pm$6.04 & 51.51$\pm$6.26 & 55.94$\pm$4.19 & 63.11$\pm$1.83 & 62.93$\pm$5.29 & 63.29$\pm$5.21 & 59.10$\pm$4.00 \\
& Ours & \textbf{65.52$\pm$2.13} & 74.75$\pm$4.17 & 56.29$\pm$5.21 & \textbf{62.38$\pm$2.84} & \textbf{66.22$\pm$2.35} & \textbf{73.69$\pm$2.47} & 58.74$\pm$3.78 & \textbf{68.68$\pm$2.16} \\
\midrule

MAT-B
& FBCSP-SVM~\cite{ang2012fbcsp} & 75.70$\pm$2.58 & 65.96$\pm$5.80 & 85.44$\pm$4.24 & 68.84$\pm$4.44 & 78.91$\pm$1.77 & 77.09$\pm$3.54 & 80.72$\pm$4.51 & 77.90$\pm$2.07 \\
& EEGNet~\cite{lawhern2018eegnet} & 75.21$\pm$2.49 & 71.23$\pm$5.01 & 79.19$\pm$4.83 & 71.66$\pm$3.71 & 70.74$\pm$2.40 & 64.31$\pm$5.98 & 77.16$\pm$5.64 & 63.92$\pm$4.71 \\
& EEGLearn~\cite{bashivan2016eeglearn} & 74.53$\pm$2.26 & 68.57$\pm$3.93 & 80.49$\pm$3.33 & 71.21$\pm$3.36 & \textbf{81.94$\pm$1.52} & 73.25$\pm$3.02 & \textbf{90.63$\pm$2.43} & 79.42$\pm$2.02 \\
& LSCCN~\cite{yu2023lsccn} & 50.06$\pm$0.49 & 50.22$\pm$0.70 & 49.90$\pm$0.60 & 50.10$\pm$0.57 & 48.76$\pm$0.59 & 49.78$\pm$0.98 & 47.74$\pm$0.88 & 49.19$\pm$0.71 \\
& BLSTM~\cite{graves2005blstm} & 66.34$\pm$1.91 & 64.61$\pm$2.68 & 68.06$\pm$2.37 & 65.38$\pm$2.08 & 80.36$\pm$1.40 & 78.85$\pm$2.46 & 81.88$\pm$3.30 & 79.91$\pm$1.51 \\
& MuLHiTA~\cite{xia2023mulhita} & 75.83$\pm$1.38 & 71.56$\pm$2.72 & 80.10$\pm$2.00 & 74.14$\pm$1.75 & 77.05$\pm$1.59 & 73.34$\pm$3.14 & 80.77$\pm$3.80 & 75.59$\pm$1.89 \\
& EEG Conformer~\cite{song2023eegconformer} & 79.81$\pm$2.09 & 71.95$\pm$4.60 & \textbf{87.66$\pm$2.68} & 75.44$\pm$3.70 & 76.87$\pm$2.05 & 73.43$\pm$4.69 & 80.31$\pm$4.30 & 73.86$\pm$3.17 \\
& EEG-Deformer~\cite{ding2025eegdeformer} & 76.50$\pm$2.41 & 71.53$\pm$4.23 & 81.46$\pm$4.63 & 73.88$\pm$3.04 & 77.16$\pm$1.91 & 73.02$\pm$4.24 & 81.30$\pm$4.37 & 74.63$\pm$2.68 \\
& CTNet~\cite{zhao2024ctnet} & 79.59$\pm$2.22 & 77.18$\pm$4.09 & 81.99$\pm$4.10 & 77.65$\pm$2.96 & 77.30$\pm$2.11 & 73.02$\pm$4.37 & 81.58$\pm$4.53 & 74.45$\pm$3.20 \\
& EEGMeNet~\cite{kongwudhikunakorn2025eegmenet} & 76.96$\pm$2.06 & 74.27$\pm$4.16 & 79.66$\pm$3.61 & 74.73$\pm$2.91 & 80.59$\pm$1.61 & 74.61$\pm$3.11 & 86.58$\pm$2.88 & 78.53$\pm$2.27 \\
& Ours & \textbf{81.15$\pm$1.52} & \textbf{77.69$\pm$2.43} & 84.61$\pm$2.04 & \textbf{80.15$\pm$1.67} & 79.31$\pm$2.02 & \textbf{86.30$\pm$1.48} & 72.32$\pm$4.52 & \textbf{81.28$\pm$1.34} \\
\bottomrule
\end{tabular}%
}
\end{table*}

The cross-session results reinforce the same argument under temporal drift. In Table~\ref{tab:cross_session}, the Ours row exceeds the EEGMeNet row in within-subject cross-session F1 by \textbf{+6.44} and \textbf{+5.42} points on N-Back and MAT-B, respectively, indicating that the learned decision structure is less sensitive to session-specific changes even for the same user. In the more challenging cross-subject cross-session setting, it achieves the highest reported F1-score on both paradigms, exceeding the EEGMeNet row in Table~\ref{tab:cross_session} by \textbf{+9.58} on N-Back and \textbf{+2.75} on MAT-B. This is the setting in which the difference between a stronger feature extractor and a better class model becomes most visible: once subject and session shifts are compounded, robustness depends on whether shifted samples can still be associated with class-relevant modes, not simply on whether the embedding backbone is expressive. The observed gains are therefore consistent with the role of the class-aware fuzzy layer as a structural aggregation mechanism over multimodal class evidence, while the backbone and optional regularizers mainly support that mechanism by producing cleaner embeddings. On MAT-B cross-subject cross-session, EEGLearn attains the highest reported ACC and SPEC, whereas the proposed framework attains the highest SEN and F1, indicating stronger workload sensitivity and overall recognition balance under the hardest distribution-shift setting considered here. These findings in turn motivate the ablation study, which helps assess whether the observed robustness is consistent with the fuzzy class model rather than with surrounding backbone components alone.

\subsection{Ablation Study}
An ablation study is conducted to separate the structural contribution of the class-aware fuzzy prototype layer from that of supporting backbone and regularization components, including SE attention, the MST block, and DML regularization. For transparency, Table~\ref{tab:ablation} reports the N-Back within-subject setting, which matches the ``Ours'' row in Table~\ref{tab:single_session}.

\begin{table}[!t]
\caption{Ablation study results on the N-Back within-subject setting (mean $\pm$ SE, \%). Mean $\pm$ SE is computed over the within-subject evaluation folds. ``w/o'' denotes removing the corresponding component.}
\label{tab:ablation}
\centering
\setlength{\tabcolsep}{5.0pt}
\renewcommand{\arraystretch}{1.10}
\scriptsize
\begin{tabular}{lcccc}
\toprule
Method & ACC(\%) & SEN(\%) & SPEC(\%) & F1(\%) \\
\midrule
Ours & \textbf{80.11$\pm$1.59} & \textbf{77.54$\pm$1.73} & \textbf{82.68$\pm$2.14} & \textbf{77.57$\pm$1.51} \\
w/o Fuzzy & 75.65$\pm$2.13 & 71.79$\pm$2.23 & 79.51$\pm$3.02 & 68.37$\pm$2.12 \\
w/o SE & 73.84$\pm$1.91 & 69.59$\pm$2.02 & 78.09$\pm$2.78 & 68.03$\pm$1.98 \\
w/o MST & 76.64$\pm$1.80 & 72.23$\pm$1.93 & 81.05$\pm$2.54 & 73.34$\pm$1.85 \\
w/o DML & 75.04$\pm$1.69 & 70.92$\pm$1.78 & 79.15$\pm$2.31 & 72.07$\pm$1.73 \\
\bottomrule
\end{tabular}
\end{table}

Removing the fuzzy prototype layer results in a clear performance drop (F1: $-9.20$ points), showing that the model does not derive its gains simply from backbone capacity; it also depends on an explicit class-aware aggregation mechanism after feature extraction. Removing the SE attention module leads to a slightly larger F1 degradation in this particular setting (F1: $-9.54$ points) and a pronounced specificity drop, indicating that adaptive channel reweighting remains important for suppressing nuisance variability before fuzzy aggregation. The MST block and DML also contribute consistently, with F1 drops of $-4.23$ and $-5.50$ points, respectively. Taken together, this ablation provides module-level support in a representative setting, showing that the fuzzy layer is important for the proposed architecture. Because the ablation is reported on the N-Back within-subject protocol, it should not be interpreted as a complete mechanism-level explanation of all cross-subject and cross-session gains. Protocol-matched cross-domain ablations, including single-prototype versus multi-prototype, hard versus soft membership, and class-aware versus class-agnostic prototypes, remain important future validation.

\subsection{Interpretability Analysis}
To further assess interpretability, we provide qualitative visualizations aligned with the proposed fuzzy prototype mechanism. These analyses matter because the paper claims not only improved robustness under shift, but also a model-intrinsic evidence interface for understanding how class evidence is aggregated. Because fuzzy neural systems can encode interpretable rule or evidence structures rather than only opaque logits \cite{alateeq2024logicfuzzy,juang2024visuallyfuzzy,zang2024linguisticfuzzy}, the proposed membership and support scores offer prototype responsibility, class-level support, and reliability-aware decision support in a unified form. The analyses should therefore be read as preliminary interpretability support rather than as a complete explanation of neural mechanisms or a definitive neurophysiological account.

\subsubsection{Feature space visualization}
\begin{figure}[!t]
    \centering
    \includegraphics[width=\linewidth]{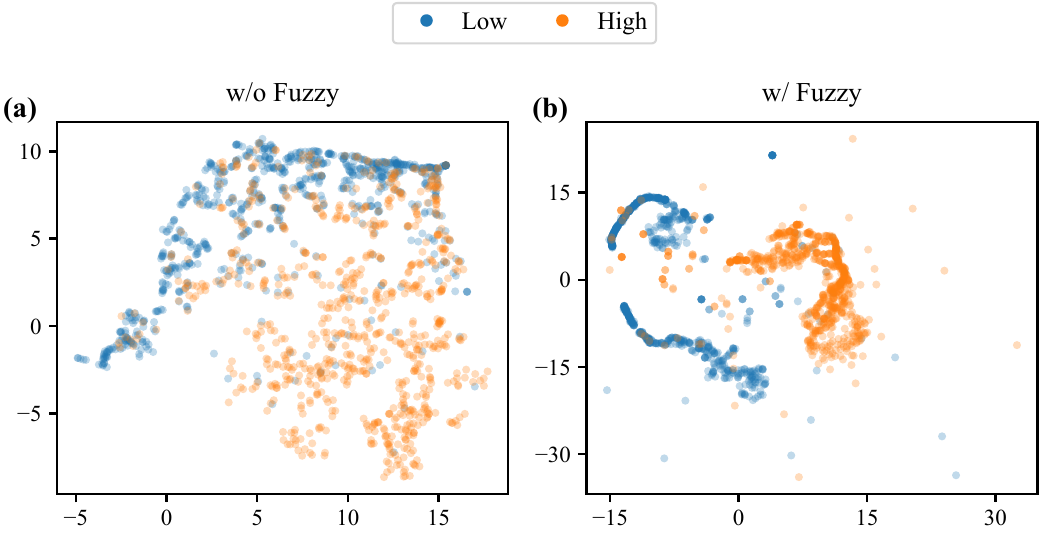}
    \caption{t-SNE visualization of the pooled features before the classifier on the N-Back within-subject setting, shown for w/o Fuzzy and w/ Fuzzy. t-SNE is used only for qualitative visualization and is not treated as quantitative evidence.}
    \label{fig:tsne}
\end{figure}

We extract high-level embeddings (e.g., the pooled feature before the classifier) and visualize the feature space using t-SNE \cite{maaten2008tsne}.
As shown in Fig.~\ref{fig:tsne}, incorporating fuzzy reasoning yields more compact intra-class clustering and clearer inter-class separation, which is consistent with the improved generalization observed in Tables~\ref{tab:single_session} and~\ref{tab:cross_session}. The visualization is not itself proof of the mechanism, but is visually compatible with the interpretation that prototype-based aggregation yields a more organized embedding space.

\subsubsection{Prototype-support margin analysis}
\begin{figure}[!t]
    \centering
    \includegraphics[width=\linewidth]{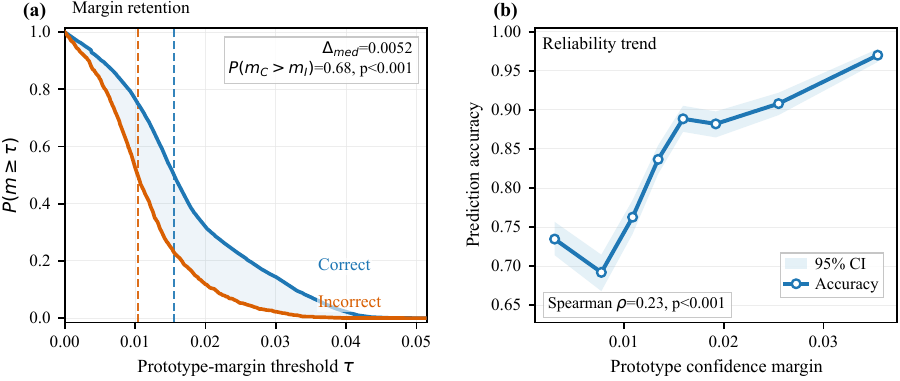}
    \caption{Reliability analysis on the N-Back within-subject setting based on the class-level prototype-support margin. The margin is computed from log-sum-exp prototype support scores across classes, not from the within-class prototype memberships. Although the plotted labels use $m$ and inherited prototype-margin wording, $m$ denotes the class-level prototype-support margin $\Delta_q$ throughout this analysis.}
    \label{fig:reliability}
\end{figure}

The within-class memberships $\mu_{k,r}$ explain which prototype supports the sample inside class $k$, but they are not normalized across classes and therefore should not be interpreted as class probabilities. For class-level reliability analysis, we instead use the cross-class prototype support $q_k(\mathbf{z})$ defined in Eq.~\eqref{eq:prototype_support}. Let $\tilde{y}$ denote the predicted class used in the reliability-analysis pipeline for each sample. The class-level prototype-support margin is written as
\begin{equation}
\Delta_q = q_{\tilde{y}}(\mathbf{z}) - \max_{k\neq \tilde{y}} q_k(\mathbf{z}),
\label{eq:prototype_support_margin}
\end{equation}
Thus, $\Delta_q$ measures the separation between the prototype support of the selected predicted class and that of its closest competing class. Fig.~\ref{fig:reliability} shows the relationship between $\Delta_q$ and accuracy, suggesting that larger prototype-support margins tend to correspond to more reliable predictions. In Fig.~\ref{fig:reliability}, the symbol $m$ in the plotted labels corresponds to the class-level prototype-support margin $\Delta_q$. This is useful precisely because the prototype-membership interface exposes two complementary views of evidence: $\mu_{k,r}$ indicates which prototype inside a class is responsible, whereas $q_k$ and $\Delta_q$ summarize class-level support and reliability.

\subsubsection{Preliminary neurophysiological support}
\begin{figure*}[!t]
    \centering
    \includegraphics[width=0.98\textwidth]{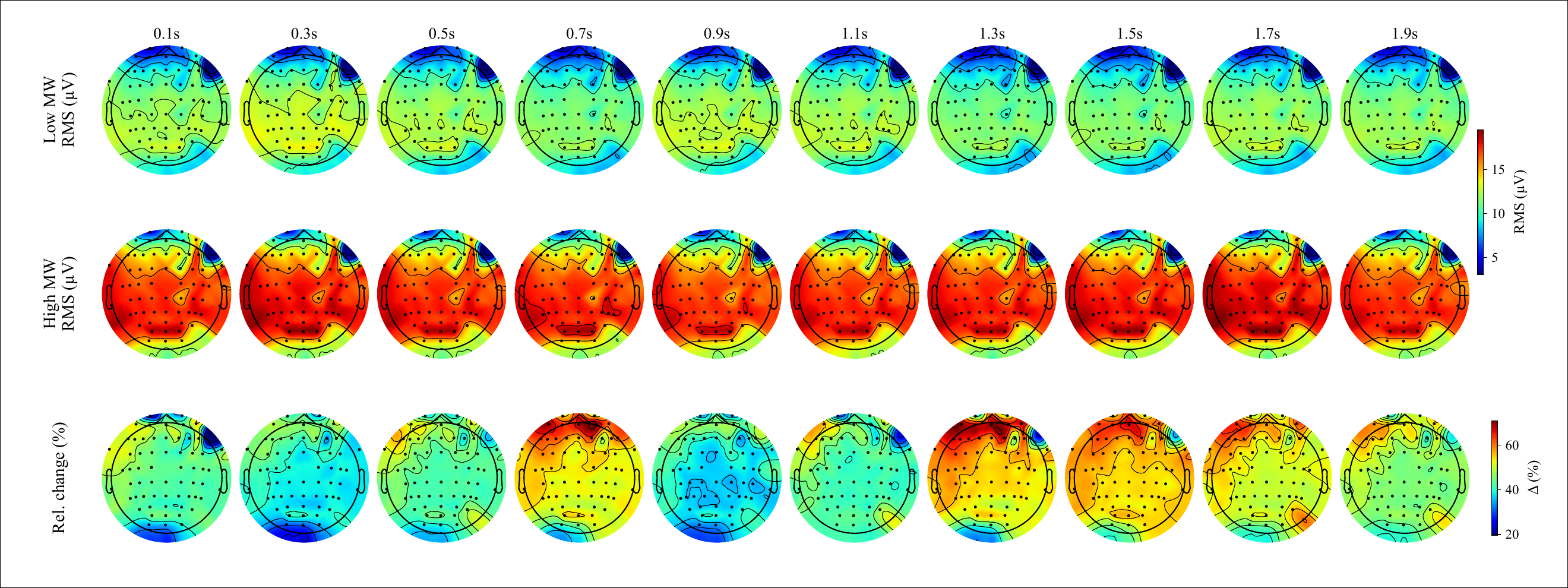}
    \caption{RMS scalp topographies for Low MW and High MW across temporal windows, and relative changes ($\Delta\%$). Topographies are used to examine preliminary neurophysiological compatibility and are not direct causal explanations of the fuzzy prototypes.}
    \label{fig:topography}
\end{figure*}

We additionally examine neurophysiological differences between Low MW and High MW conditions.
Fig.~\ref{fig:topography} presents RMS scalp topographies across temporal windows and their relative changes ($\Delta\%$), highlighting systematic spatiotemporal differences between workload levels. These visualizations should be interpreted as preliminary neurophysiological compatibility: the workload-related distinctions reflected by the model are compatible with observable EEG pattern differences, rather than constituting direct evidence of a complete neural mechanism. Taken together, the result sections therefore support a coherent claim: deployment-oriented robustness improves when class structure is modeled explicitly, and that structure leaves interpretable prototype-support traces.

\section{Discussion}
The empirical results are most useful when read as evidence about decision geometry rather than as another leaderboard update. The central question is therefore why the observed gains are better explained by class evidence restructuring than by generic increases in backbone strength.

\subsection{Framework-Level Interpretation}
The proposed method is best interpreted as a re-parameterization of EEG workload classification geometry under triple uncertainty. Conventional end-to-end classifiers map an embedding directly to logits, implicitly assuming that the learned discriminative boundary can absorb subject/session variability and ambiguous state transitions. In contrast, the present framework inserts a class-aware fuzzy evidence layer between representation learning and decision making. The backbone mainly reduces signal stochasticity, while the fuzzy layer represents each workload label as a set of learnable local modes and uses memberships to aggregate evidence. Therefore, the model does not require all samples from the same class to collapse into one centroid; shifted samples can remain supported by different class-relevant prototypes. This framing is consistent with the growing view that EEG generalization is a dataset-shift problem \cite{apicella2024eeggenschift}, that workload modeling is affected by task heterogeneity \cite{pusica2025mwlreview,wang2024scda_mwl}, and that fuzzy learning provides a principled interface for uncertainty-aware and interpretable evidence aggregation \cite{lu2024fuzzyml,alateeq2024logicfuzzy,juang2024visuallyfuzzy,gu2024spafis}.

\subsection{Key Findings and Connection to the Motivation}
This work is motivated by a deployment problem that has become increasingly explicit in recent EEG generalization reviews and workload studies: good subject-dependent accuracy is insufficient when the operating condition involves unseen users, temporally separated sessions, and heterogeneous workload paradigms \cite{apicella2024eeggenschift,pusica2025mwlreview,kongwudhikunakorn2025eegmenet}. The results should therefore be read against this criterion. The main empirical pattern is not merely that the proposed framework performs well, but that its gains are most pronounced in the protocols where domain shift matters most.

This pattern supports the paper's central claim that the bottleneck is not only feature extraction quality, but also how class evidence is organized after embedding extraction. The backbone remains necessary, yet the observed improvement is more coherently attributed to class-aware fuzzy evidence restructuring: the model replaces a single discriminative class boundary with a class-conditioned multi-prototype evidence manifold. That shift in geometry is what differentiates the present framework from a generic deeper EEG classifier.

\subsection{Why Class-Aware Fuzzy Prototypes Improve Cross-Domain Generalization}
EEG workload signatures are non-stationary across subjects and sessions \cite{apicella2024eeggenschift}, and workload manifestations also vary with task structure and elicitation paradigm \cite{pusica2025mwlreview,wang2024scda_mwl}. Under such variation, samples sharing the same label need not remain close to one centroid. A model that assumes unimodal classes must either over-compress the class or rely on increasingly fragile boundaries.

The class-aware fuzzy layer changes this geometry in a more suitable way. By maintaining multiple prototypes for each class and matching samples through soft memberships, it allows shifted samples to remain close to some class-relevant prototypes even when their absolute embedding coordinates drift. This is the key reason the mechanism is compatible with domain shift: robustness is obtained by preserving access to class-relevant modes, not by pretending that all modes should collapse to a single location. In this sense, the fuzzy layer transforms classification from one-shot discrimination into class-conditioned evidence aggregation over multiple candidate supports.

\subsection{Complementary Roles of the Backbone and the Fuzzy Multi-Prototype Mechanism}
The overall framework should not be interpreted as a collection of equally novel components. EEGCNNStem, Transformer, MST, and SE are supporting modules whose responsibility is to produce a stable embedding with plausible temporal-spatial structure and reduced nuisance variation. They improve the conditions under which the main mechanism operates, but they do not by themselves solve the class-conditional multimodality problem.

The fuzzy layer is the part that changes the decision rule. Relative to EEGMeNet and related end-to-end baselines, the difference is not simply that an additional module is appended, but that the class representation itself is redefined \cite{kongwudhikunakorn2025eegmenet}. Ablation evidence is consistent with this reading: removing the fuzzy layer produces a marked degradation in the reported representative setting, supporting the interpretation that evidence restructuring matters beyond backbone capacity alone. Metric regularization and DANN remain auxiliary objectives. They may sharpen separation or reduce source-side bias, but the main methodological contribution is the fuzzy multi-prototype evidence manifold.

\subsection{Interpretability: Prototype- and Membership-Based Evidence}
Beyond predictive performance, the proposed layer exposes a prototype-membership interface that makes the internal evidence more accessible than in ordinary end-to-end classifiers. The within-class memberships $\mu_{k,r}$ quantify which prototype inside class $k$ is responsible for the support, whereas the class-level scores $q_k$ summarize how strongly each class is supported by its prototype set. The decision can therefore be read as graded evidence aggregation rather than as an opaque final logit. Because fuzzy neural systems can encode interpretable rule or evidence structures rather than only opaque logits \cite{alateeq2024logicfuzzy,juang2024visuallyfuzzy,zang2024linguisticfuzzy}, the proposed membership and support scores provide an intrinsic evidence interface. This is why the interpretability claim in this paper is model-intrinsic rather than post hoc.

The prototype-support-margin result is especially useful in this regard. Larger prototype-support margins tend to coincide with higher prediction accuracy, suggesting that $\Delta_q$ can support reliability-aware decision making at the model level. In practical terms, uncertain predictions can be identified not only from the final class score but from weak or diffuse prototype support. This does not amount to a full neurophysiological explanation, but it does provide operationally meaningful internal evidence.

\subsection{Practical Implications for Real-World Workload Monitoring}
Real-world workload monitoring often requires calibration-free or minimally calibrated operation across days and users \cite{apicella2024eeggenschift,kongwudhikunakorn2025eegmenet}. The present findings suggest that this goal may benefit from explicitly modeling class-relevant multimodality rather than relying exclusively on stronger backbones or global alignment. Prototype-support outputs also offer a practical interface for reliability-aware warning policies, which is relevant in safety-critical settings where unstable predictions can be costly. These implications, however, should be interpreted together with the study's current limitations.

\subsection{Limitations and Future Directions}
Several limitations motivate future research.
\textbf{(1) Prototype cardinality and mechanism-level controls.} The number of prototypes per class is currently selected empirically, and different paradigms may favor different prototype cardinalities. The current ablation is module-level and is reported in one representative setting. Future work should therefore include protocol-matched cross-subject and cross-session ablations, as well as single-prototype versus multi-prototype, hard versus soft membership, and class-aware versus class-agnostic prototype controls, together with adaptive prototype growth/pruning strategies.
\textbf{(2) Stronger interpretability and statistical validation.} While prototypes and memberships provide a prototype-membership interpretability interface, further validation using statistical consistency tests across subjects/sessions and alignment with neurophysiological priors would strengthen interpretability claims. Although mean $\pm$ SE is reported throughout, formal paired significance testing across evaluation folds is not included.
\textbf{(3) Literature-contextualization scope.} The baseline selection is literature-guided and follows transparent screening logic, but it is not an independent systematic review or bibliometric study. A full PRISMA-style review of fuzzy EEG workload classification would require broader quantitative synthesis beyond the scope of this empirical paper.
\textbf{(4) Broader deployment conditions.} The present study focuses on generalization-oriented deployment rather than computational deployment. Full-model parameter, FLOP, and latency profiling would be needed before claiming suitability for resource-constrained edge devices. Future studies should also assess robustness under more diverse sensor layouts, device characteristics, and real-world artifact conditions.
\textbf{(5) Beyond binary workload.} Extending the framework to multi-level or continuous workload estimation is a natural direction, where fuzzy mechanisms may provide additional benefits for handling uncertainty and gradual state transitions.
These limitations qualify the current claims while also clarifying the takeaway carried into the conclusion: the present evidence supports class-aware fuzzy modeling as a promising route toward deployment-oriented EEG workload recognition.

\section{Conclusion}
This paper addresses deployment-oriented EEG workload recognition by explicitly modeling class-conditional multimodality under signal stochasticity, physiological variability, and semantic ambiguity. The proposed class-aware fuzzy multi-prototype layer converts embeddings into fuzzy class evidence through prototype memberships, thereby improving robustness while providing model-intrinsic interpretability through the prototype-membership interface.

Experiments across four representative workload paradigms and multiple target-free generalization protocols support this perspective. The strongest gains appear in the more difficult cross-subject and cross-session settings, while the prototype-support and topographic analyses provide preliminary evidence for reliability-aware interpretation and neurophysiological compatibility. These results support fuzzy prototype modeling as a promising route for deployment-oriented workload decoding, although adaptive prototype selection and stronger neurophysiological validation remain important future directions.

\end{document}